\documentclass{article}
\usepackage{microtype}
\usepackage{graphicx}
\usepackage{booktabs}
\usepackage{xurl}
\usepackage{hyperref}
\usepackage[preprint]{icml2027}
\makeatletter
\renewcommand{\printAffiliationsAndNotice}[1]{\global\icml@noticeprintedtrue}
\renewcommand{\bottomtitlebar}{\vskip .14in\hrule height1pt\vskip .13in}
\makeatother
\usepackage{amsmath,amssymb,mathtools}
\usepackage{algorithm,algorithmic}
\usepackage{multirow}
\usepackage{array,tabularx,siunitx,colortbl}
\definecolor{oursbg}{gray}{0.94}
\definecolor{groupbg}{gray}{0.965}
\newcolumntype{L}[1]{>{\raggedright\arraybackslash}p{#1}}
\newcolumntype{C}[1]{>{\centering\arraybackslash}p{#1}}
\newcolumntype{Y}{>{\raggedright\arraybackslash}X}
\newlength{\resulttokenwidth}
\icmltitlerunning{ActiViM: From Visual Compression to Active Memory}
\begin{document}
\twocolumn[
\icmltitle{ActiViM: From Visual Compression to Active Memory\\for Long-Horizon Agents}
\begin{icmlauthorlist}
{\large
\textbf{Jinyu Li}$^{*1,2}$,\quad
\textbf{Chenhao Hu}$^{*2}$,\quad
\textbf{Hao Fang}$^{*1}$,\quad
\textbf{Longhui Zhang}$^{2}$,\quad
\textbf{Bin Chen}$^{\dagger2}$,\quad
\textbf{Shu-Tao Xia}$^{1}$
}\par\vspace{5pt}
$^{1}$Tsinghua Shenzhen International Graduate School, Tsinghua University\par\vspace{2pt}
$^{2}$Harbin Institute of Technology, Shenzhen
\end{icmlauthorlist}
\icmlkeywords{Long-horizon agents, visual memory, context management, reinforcement learning}
\vskip 0.1in
]
\printAffiliationsAndNotice{}
\begingroup
\renewcommand{\thefootnote}{\fnsymbol{footnote}}
\footnotetext[1]{Equal contribution.}
\footnotetext[2]{Corresponding author.}
\endgroup
\hypersetup{
pdftitle={ActiViM: From Visual Compression to Active Memory for Long-Horizon Agents},
pdfauthor={Jinyu Li, Chenhao Hu, Hao Fang, Longhui Zhang, Bin Chen, Shu-Tao Xia},
pdfsubject={}
}
\begin{abstract}
Long-horizon agents need to retain evidence from earlier interactions for later decisions while limiting the cost of repeatedly processing their growing history. Optical memory offers a compact visual representation of this history, but existing pipelines rely on prescribed compression schedules. We introduce ActiViM, an active visual-memory framework that aligns memory use with task progress. ActiViM retains summaries and an archive directory in working context while preserving source details in external visual archives. This separation lets the agent choose when to remove selected history from its input and when to read its details again. After dual-role SFT, online GRPO jointly trains the agent and compressor. It uses task success and cumulative token cost over complete trajectories to capture how memory decisions affect later inputs. Experiments across five benchmarks on \mbox{Qwen3.5-4B} and \mbox{Qwen3.5-9B} show that ActiViM improves task accuracy while reducing cumulative token use and prefix-reuse FLOPs.
\end{abstract}

\begin{figure*}[t]
\centering
\includegraphics[width=\textwidth]{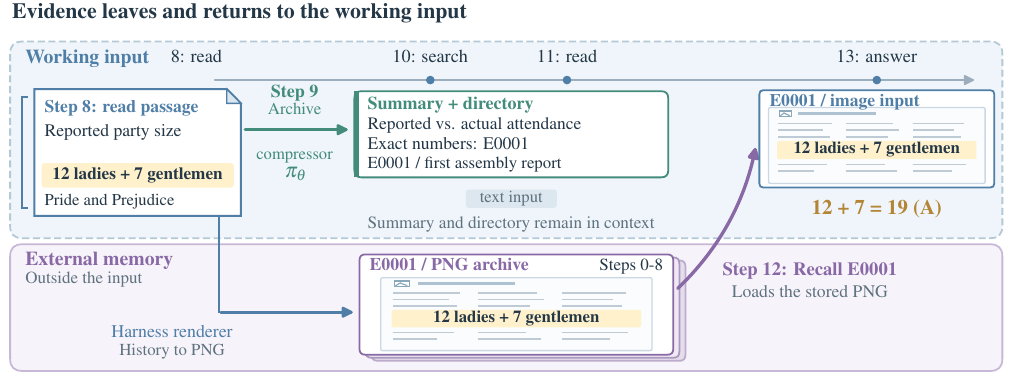}
\caption{\textbf{ActiViM's memory lifecycle on a NovelQA question.} The blue region shows the working input; the purple region contains the external image archive of the selected history. Search proceeds with the summary and directory, and recall later returns the image for the final calculation. Excerpts from \textit{Pride and Prejudice} are abbreviated; Appendix~\ref{app:cases} gives the source evidence.}
\label{fig:mechanism}
\end{figure*}

\section{Introduction}
Long-horizon agents accumulate tool outputs, reasoning traces, and completed-subtask records throughout a task \citep{react,compression_survey}. Rereading this growing history in subsequent model calls increases cumulative token usage. Optical memory reduces this burden by rendering history as images that vision-language models read directly \citep{agentocr,memocr}. By representing history with fewer visual tokens, it allows the agent to retain more of the accumulated evidence within the same context budget \citep{deepseekocr,glyph}.

Prior optical-memory pipelines construct memory on prescribed schedules, updating the history image after each interaction or rewriting it as each text chunk arrives \citep{agentocr,memocr}. The agent does not select which historical intervals to move out of the working context or when to retrieve their details. In long-horizon tasks, however, information that is no longer needed for the current step may become relevant again several steps later. Keeping it in every intervening input incurs repeated token costs. Discarding it without a retrievable source leaves later decisions dependent on the information preserved in the summary.

We introduce \textbf{ActiViM}, an active visual-memory framework that adapts the working context to task progress. The agent decides when and which history to archive and when to recall it, while the same model acts as a compressor to generate the summary and directory topic. The summary replaces the selected interval, while a fixed renderer preserves its visible content as an external image. The directory lists archive IDs with topics and covered ranges. The agent continues with compact memory, recalling the image when later decisions need its details, as shown in Figure~\ref{fig:mechanism}.

A memory decision affects the cost of subsequent calls: archiving incurs a compressor call but shortens later inputs, while a recalled image adds visual tokens to each input that contains it. We therefore design an objective for learning memory decisions from complete-trajectory task outcomes and token costs, and optimize the shared policy with group relative policy optimization (GRPO). After dual-role supervised fine-tuning (SFT), task feedback trains all outputs, while efficiency feedback compares successful trajectories and targets the routing and memory fields that shape future inputs. A success-dependent gate applies efficiency feedback more frequently as group success rises.

Across five benchmarks on Qwen3.5-4B and Qwen3.5-9B, ActiViM improves task accuracy while reducing cumulative token use and prefix-reuse FLOPs. The 4B ablations show that proactive archiving improves accuracy and cost over passive compression, removing recall lowers accuracy, and visual recall reduces token use relative to text recall. Training ablations further show that efficiency feedback lowers token use and FLOPs, while field-specific assignment and success-dependent gating improve task completion.

Our contributions are as follows:
\begin{itemize}
\item We propose ActiViM, an active visual-memory framework that lets agents control when and which history to compress, retaining compact summaries in context and source details in visual archives for on-demand access.
\item We develop a training objective for active memory management that links the agent and compressor through complete-trajectory outcomes and costs, with field-specific efficiency feedback regulated by task success.
\item We demonstrate accuracy and efficiency gains across five benchmarks on Qwen3.5-4B and Qwen3.5-9B, with 4B ablations establishing the roles of active memory control, visual recall, and efficiency learning.
\end{itemize}

\section{Related Work}
\textbf{Context representation and storage.} Long-context performance depends on evidence placement \citep{lostmiddle} and representation. Compression methods select prompt tokens \citep{llmlingua,llmlingua2,longllmlingua}, encode instructions and passages into learned memories \citep{gist,autocompressors,icae}, or retain KV states using attention scores, initial-token sinks, or prompt salience \citep{h2o,streamingllm,snapkv}. External memory complements compression by storing information outside the working context for later retrieval \citep{rag}. MemGPT manages working and external memory \citep{memgpt}. Such systems maintain records through selective updates and links \citep{memorybank,mem0,amem}, staged consolidation \citep{lightmem}, and learned updating and retrieval filtering \citep{memoryr1}.

\textbf{Visual memory.} Rendering text as images offers a different way to compress context \citep{vist,deepseekocr,glyph}. This representation has been extended to reasoning reuse \citep{vtcr1} and evaluated for retrieval, reasoning, and memory \citep{vtcbench}. AgentOCR renders interaction histories, while MemOCR maintains rich-text visual memory \citep{agentocr,memocr}. Their construction schedules follow interactions or incoming text chunks; the acting agent does not choose when or which history to compress. Other approaches recover verbatim text from visual archives \citep{ocrmemory} or distill text-history policies for visual-history inputs \citep{caps}. ActiViM keeps visual archives outside the working context until the agent requests their details.

\textbf{Memory control during task execution.} Task progress changes which history an agent needs for subsequent decisions. Prior methods summarize completed subgoals with detailed retrieval \citep{hiagent}, optimize compression guidelines from failures \citep{acon}, and learn compact states or reasoning across summaries \citep{resum,mem1}. Learned operations include folding, pruning, and writing \citep{agentfold,memact}, while ContextPilot samples branches at editing decisions \citep{contextpilot}. ACM learns agent-initiated summarization and offloading through on-policy distillation (OPD), with a separate reader for archive queries \citep{acm}.

Prior work learns compression and context control from task outcomes and resource costs \citep{agentocr,ddca,clm}. ActiViM jointly trains the agent and compressor, evaluating memory actions, summaries, and directory topics through complete-trajectory outcomes and token costs. Task feedback covers all outputs, while efficiency feedback targets the routing and memory fields that shape subsequent inputs, linking memory construction to its use during task execution.

\section{ActiViM: Active Visual Memory}
\label{sec:memory}
ActiViM separates the working context used for ongoing decisions from external visual archives that retain previously processed history. The agent controls archive timing, history selection, and visual recall, while the same policy acts as a compressor to generate summaries and directory topics. The harness executes these operations, updates the working context, and preserves the selected history for later access.

\subsection{Working Context and External State}
Let $\pi_\theta$ denote the shared vision-language policy. At decision $t$, the agent receives the task and tool definitions together with its working memory
\begin{equation}
    M_t=(H_t,D_t,V_t),
\end{equation}
where $H_t$ contains text history blocks and local summaries, $D_t$ is a persistent archive directory, and $V_t$ is either empty or one recalled image. The external store $B_t$ maps archive IDs to rendered images of the selected history. Each directory entry records an archive's ID, covered range, and topic, allowing the agent to select stored content without loading it into the current input. Each summary occupies the position of its selected interval in $H_t$, so local summaries and uncompressed observations can coexist. The directory retains access to the source history after that interval has been replaced. As execution proceeds, new task observations append text to $H_t$, while the current image $V_t$ remains available alongside the updated text history.

\subsection{Archive Creation and Recall}
\textbf{Proactive archiving.} The agent initiates archiving by selecting a contiguous interval of history, identified by its first and last steps. This choice is available alongside ordinary task actions, giving the agent control over both the timing and scope of archiving. The agent can thus move lengthy records of completed stages out of the working context while retaining information relevant to its current decisions.

The harness passes the agent's visible context, the marked interval, and any current image to a separate compressor session of $\pi_\theta$. The surrounding context guides which information to retain for the ongoing task, while the marked interval determines the content to summarize. The compressor produces a local summary to replace the selected interval and a topic description for the archive directory. These outputs serve complementary roles: the summary supports continued task execution, and the topic supports selection of the archive during later recall.

During archiving, the harness renders the selected visible blocks as image $I_e$, assigns ID $e$, and updates
\begin{align}
 H_{t+1}&=H_t[a{:}b\leftarrow s_e],\\
 D_{t+1}&=D_t\cup\{(e,[a,b],u_e)\},\\
 B_{t+1}&=B_t\cup\{e\mapsto I_e\},
\end{align}
where $a$ and $b$ are the inclusive start and end step IDs of the selected interval, $s_e$ is the local summary, and $u_e$ is the directory topic. The new image $I_e$ enters the external store, while the current visual input $V_t$ remains unchanged.

An archive image preserves the selected content as it appears at creation time. Re-archiving an earlier summary renders that summary into the new image; the underlying history remains accessible through its original directory entry. The agent can therefore shorten working history across task stages while retaining access to source records.

\textbf{On-demand visual recall.} As the task's information needs change, the agent selects an archive by its directory identifier and requests its image. Recall sets $V_{t+1}=I_e$, loading the complete archive image in place of the previous recalled image. The image remains available until the agent recalls another archive, allowing it to combine recovered details with new observations across subsequent decisions.

Separating working memory from visual archives lets the summary focus on the current task state while keeping omitted details accessible. Information that is temporarily irrelevant can leave the working context and become useful again as the task develops. The agent can continue with compact memory during the intervening steps, then consult the archive as its information needs change. Visual recall gives the agent direct access to the archived history through a compact image representation, complementing the task state retained in the summary.

Archiving and recall therefore affect future inputs in different ways. Archiving reduces the history carried into subsequent calls, while recall introduces visual content that remains available for further decisions. Their value depends on how long the compact context is used and how the recovered information supports task completion. These delayed effects link memory management to the outcome and cost of the complete task trajectory.

\begin{figure*}[t]
\centering
\includegraphics[width=\textwidth]{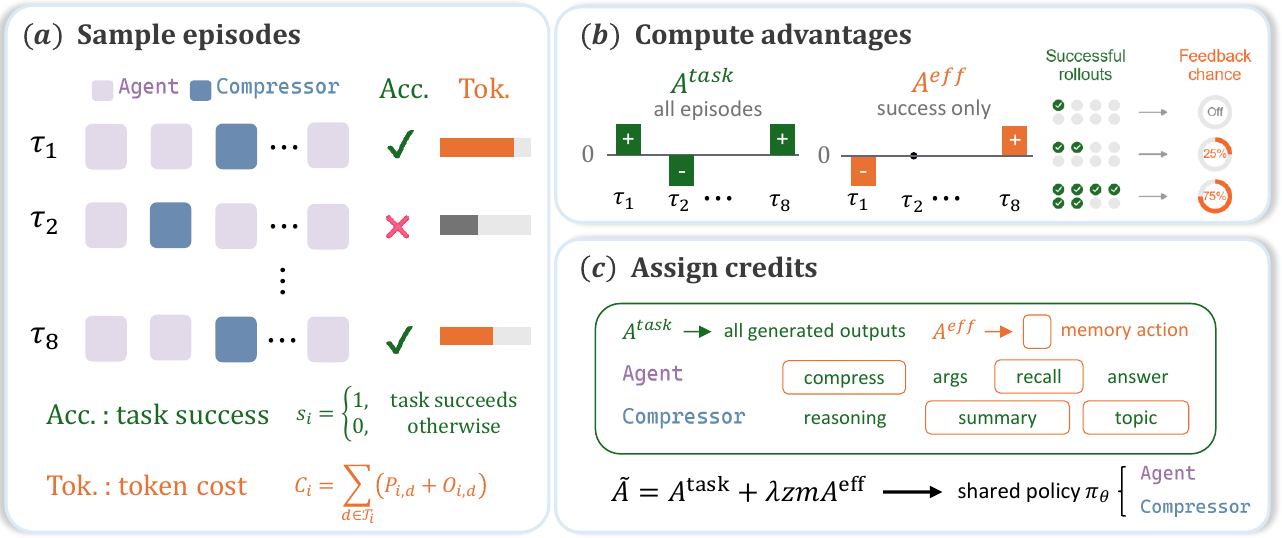}
\caption{\textbf{Learning cost-aware memory decisions.} Complete-trajectory feedback links memory construction and use. Task feedback promotes completion, while efficiency feedback guides routing and memory decisions by comparing costs among successful trajectories. A shared success-dependent gate regulates cost pressure.}
\label{fig:training_signals}
\end{figure*}

\section{Learning Cost-Aware Memory Decisions}
\label{sec:training}
We train memory decisions using task success and cumulative token cost (Figure~\ref{fig:training_signals}). Dual-role SFT initializes the shared agent--compressor policy, and online GRPO assigns complete-trajectory feedback to both roles. Efficiency learning compares successful solutions, adapts its frequency to group success, and targets fields that shape future inputs.

\subsection{Evaluating the Complete Trajectory}
Archiving adds a compressor call before shortening the context, whereas a recalled image contributes visual tokens while it remains active. We evaluate these effects over complete episodes. Let $\mathcal T_i$ denote the set of main-agent and compressor calls in episode $i$, with $P_{i,d}$ input tokens, including processed visual tokens, and $O_{i,d}$ generated tokens at call $d$. The cumulative token cost is
\begin{equation}
 C_i=\sum_{d\in\mathcal T_i}(P_{i,d}+O_{i,d}).
 \label{eq:cost}
\end{equation}
Retained text and recalled images contribute to this cost each time they appear in a model input. We pair this cost with the final task outcome to evaluate memory decisions through the continuation they induce.

\subsection{Training Both Roles}
We initialize a shared policy through full-parameter SFT on both the main-agent and compressor roles, jointly training it to construct compact memory and use it for continued task execution. Successful teacher trajectories demonstrate appropriate tool use and provide SFT supervision for agent actions and compressor outputs.

Online GRPO starts from this SFT checkpoint. For each task, a frozen rollout policy generates $G$ independent complete episodes with separate memory states. The agent and compressor share parameters and receive feedback from the final task outcome. Each summary shapes later agent decisions, including whether to recall archived information. On-policy collection connects memory construction to its subsequent use: the compressor learns from continuations produced by the current agent, while the agent learns to act on the current compressor's outputs. Successful and failed executions form the comparison group for their joint update.

\subsection{Separate Task and Efficiency Advantages}
We separate learning to complete the task from learning to complete it economically. Task feedback compares outcomes across the full rollout group, while efficiency feedback compares the costs of successful solutions. Let $s_i\in\{0,1\}$ indicate task success, $\bar s$ its group mean, and $n=\sum_i s_i$ the number of successful episodes. We define the task advantage as
\begin{equation}
 A_i^{\mathrm{task}}=\frac{s_i-\bar s}{\sigma_s+\epsilon},
\end{equation}
where $\sigma_s$ denotes the population standard deviation of task outcomes, and $\epsilon>0$ ensures numerical stability.

We evaluate efficiency relative to the cost of successful SFT execution. For each dataset, we calibrate $C_0>0$ as the median successful cost of the starting SFT policy on training tasks under the same role budgets. Holding this reference fixed gives cost preferences a consistent scale throughout online training. We map each episode's cumulative cost to the efficiency score
\begin{equation}
 e_i=\frac{1}{1+C_i/C_0}.
\end{equation}
Centering these scores within the successful subset of the rollout group gives
\begin{equation}
 A_i^{\mathrm{eff}}=
 \begin{cases}
 e_i-\frac{1}{n}\sum_{j:s_j=1}e_j,&s_i=1,\ n\geq2,\\
 0,&\text{otherwise}.
 \end{cases}
\end{equation}
Success conditioning makes cost a preference among executions that achieve the task objective. Memory decisions are evaluated through both their immediate cost and the continuation they induce, linking the efficiency signal to the complete solution. We use the centered scores without standard-deviation normalization to preserve the magnitude of differences between efficiency scores.

Continuously applying efficiency feedback can bias learning toward token reduction at the expense of task completion. We therefore use the current rollout group's success rate to control how often efficiency advantages enter the update:
\begin{equation}
 p=\begin{cases}0,&n<2,\\n/G,&n\geq2,\end{cases}
 \qquad z\sim\operatorname{Bernoulli}(p).
 \label{eq:gate}
\end{equation}
With few successful trajectories, the gate reduces pressure to economize while the policy learns to solve the task. More successful alternatives permit more frequent cost refinement. The agent and compressor share the same draw of $z$ throughout each joint update, coordinating the efficiency feedback used to construct memory and act on it.

\subsection{Assigning Efficiency to Memory Decisions}
Task success provides supervision for all generated content. We assign efficiency feedback according to each output's role in shaping subsequent computation: routing determines which operations occur, while memory fields construct or select the context of later calls. An archive boundary or recall target can be specified in a few tokens yet change the contents of many later inputs. This allocation concentrates cost pressure on context management while task feedback trains the policy to use that context for reasoning and task completion. For generated token $k$ at call $d$, a binary mask $m_{i,d,k}\in\{0,1\}$ determines whether efficiency feedback enters the combined advantage:
\begin{equation}
 \widetilde A_{i,d,k}=A_i^{\mathrm{task}}+
 \lambda z m_{i,d,k}A_i^{\mathrm{eff}},
 \label{eq:advantage}
\end{equation}
where $\lambda$ controls the strength of efficiency feedback. The mask is one for tokens specifying the chosen action, archive boundaries, and recall target, together with the compressor's summary and directory topic. The mask is zero for task arguments, reasoning, and final answers. Table~\ref{tab:masks} in Appendix~\ref{app:training} details the field assignments.

A shorter summary reduces the text carried into later calls, but omitting useful information can require additional search or recall. By evaluating both effects over complete successful trajectories, efficiency feedback favors memory that balances compact context with the information needed to guide subsequent task decisions.

\subsection{Updating under Rewritten Contexts}
ActiViM changes the policy's working context during execution. Archiving replaces selected history with a summary and updates the directory, while recall replaces the active image. A later context can therefore omit details that motivated an earlier action or contain information recalled only afterward. Each decision is therefore evaluated in its original context, preserving the information available to the policy at that point in the trajectory.

We evaluate each generated token under its original multimodal input and output prefix, using the same conditioning for the updated and rollout policies. For the agent, this preserves the memory state that prompted each task action, archive selection, or recall. For the compressor, it preserves the information from which the summary and directory topic were constructed. Later agent decisions are evaluated under their own contexts, including the compact memory produced by preceding compression.

We pair these preserved decision contexts with task and efficiency advantages from the complete episode. The resulting feedback reflects both memory construction and its downstream use, including later access to archived details. Both roles therefore learn from the same task outcome and cumulative cost, with each update conditioned on the information available when its output was generated.

\begin{table*}[t]
\caption{\textbf{Comparison of ActiViM and baseline methods on Qwen3.5-4B and Qwen3.5-9B.} We report accuracy or task success (\%) and mean cumulative tokens per task (K). ACM, AgentOCR, and MemOCR use their respective harness mechanisms; ACM-Post-Trained uses the authors' publicly released trained model. ActiViM (harness), ActiViM (SFT), and ActiViM use the base, SFT, and SFT+GRPO checkpoints with our interface. Bold marks the highest accuracy within each backbone.}
\label{tab:main}
\centering
\begingroup
\small
\renewcommand{\arraystretch}{1.05}
\setlength{\tabcolsep}{3pt}
\setlength{\resulttokenwidth}{\dimexpr(\linewidth-286pt)/5\relax}
\begin{tabular}{L{80pt}*{5}{S[table-format=2.2,table-column-width=28pt]S[table-format=4.2,table-column-width=\resulttokenwidth]}}
\toprule
\multirow{2}{*}{\textbf{Method}} & \multicolumn{2}{c}{\textbf{BC+}} & \multicolumn{2}{c}{\textbf{NovelQA}} & \multicolumn{2}{c}{\textbf{$\boldsymbol{\infty}$Bench}} & \multicolumn{2}{c}{\textbf{LongMemEval-S}} & \multicolumn{2}{c}{\textbf{ALFWorld}} \\
\cmidrule(lr){2-3}\cmidrule(lr){4-5}\cmidrule(lr){6-7}\cmidrule(lr){8-9}\cmidrule(lr){10-11}
 & \multicolumn{1}{c}{Acc.$\uparrow$} & \multicolumn{1}{c}{Tokens$\downarrow$} & \multicolumn{1}{c}{Acc.$\uparrow$} & \multicolumn{1}{c}{Tokens$\downarrow$} & \multicolumn{1}{c}{Acc.$\uparrow$} & \multicolumn{1}{c}{Tokens$\downarrow$} & \multicolumn{1}{c}{Acc.$\uparrow$} & \multicolumn{1}{c}{Tokens$\downarrow$} & \multicolumn{1}{c}{Acc.$\uparrow$} & \multicolumn{1}{c}{Tokens$\downarrow$} \\
\midrule
\multicolumn{11}{c}{\textit{Qwen3.5-4B}} \\
ReAct & 16.67 & 2023.7 & 80.71 & 584.0 & 75.11 & 329.1 & 73.40 & 185.1 & 49.25 & 283.3 \\
FIFO & 16.67 & 1487.1 & 78.86 & 447.0 & 76.42 & 322.0 & 71.60 & 203.3 & 48.51 & 283.2 \\
LLMLingua-2 & 12.67 & 534.1 & 73.98 & 214.8 & 76.86 & 344.5 & 73.20 & 181.4 & 49.25 & 284.9 \\
ACM & 28.67 & 3157.5 & 61.82 & 1152.4 & 38.86 & 598.4 & 14.00 & 567.6 & 49.25 & 460.6 \\
AgentOCR & 3.33 & 58.7 & 37.25 & 43.6 & 37.55 & 17.9 & 41.00 & 41.3 & 19.40 & 252.1 \\
MemOCR & 10.67 & 94.6 & 61.56 & 23.5 & 51.09 & 15.7 & 51.60 & 11.4 & 38.81 & 219.3 \\
ActiViM (harness) & 22.67 & 3249.7 & 82.56 & 469.5 & 77.73 & 424.9 & 76.60 & 187.1 & 54.48 & 246.1 \\
ActiViM (SFT) & 28.67 & 1927.3 & 85.87 & 329.2 & 79.48 & 344.2 & 79.60 & 192.3 & 58.21 & 244.2 \\
\rowcolor{oursbg} \textbf{ActiViM} & \bfseries 39.33 & 1383.3 & \bfseries 89.56 & 201.6 & \bfseries 83.84 & 284.9 & \bfseries 84.40 & 174.0 & \bfseries 64.93 & 195.7 \\
\midrule
\multicolumn{11}{c}{\textit{Qwen3.5-9B}} \\
ReAct & 28.00 & 1305.2 & 86.79 & 168.7 & 84.28 & 294.2 & 78.60 & 143.0 & 71.64 & 199.9 \\
FIFO & 24.67 & 1329.6 & 85.07 & 164.1 & 78.17 & 283.4 & 75.40 & 148.4 & 71.64 & 201.3 \\
LLMLingua-2 & 13.33 & 525.3 & 81.64 & 132.3 & 81.66 & 249.2 & 75.40 & 150.2 & 68.66 & 205.4 \\
ACM & 31.33 & 2918.3 & 64.73 & 1236.7 & 24.89 & 342.8 & 13.40 & 122.4 & 76.12 & 535.7 \\
ACM-Post-Trained & 42.00 & 2786.7 & 77.54 & 817.4 & 36.68 & 620.8 & 16.80 & 191.7 & 73.88 & 277.1 \\
AgentOCR & 6.00 & 145.1 & 32.23 & 35.2 & 35.81 & 29.8 & 41.40 & 101.5 & 41.79 & 286.2 \\
MemOCR & 10.00 & 105.8 & 73.18 & 20.8 & 61.57 & 14.7 & 55.80 & 11.0 & 49.25 & 133.8 \\
ActiViM (harness) & 30.00 & 2033.9 & 87.19 & 209.7 & 85.15 & 316.2 & 79.00 & 194.1 & 73.13 & 228.4 \\
ActiViM (SFT) & 38.67 & 1812.3 & 89.70 & 176.2 & 88.21 & 287.6 & 85.00 & 172.9 & 77.61 & 183.3 \\
\rowcolor{oursbg} \textbf{ActiViM} & \bfseries 48.00 & 1209.2 & \bfseries 91.02 & 124.2 & \bfseries 91.27 & 204.1 & \bfseries 87.20 & 164.8 & \bfseries 83.58 & 142.7 \\
\bottomrule
\end{tabular}
\endgroup
\space
\end{table*}

\section{Experiments}
\label{sec:experiments}
\subsection{Experimental Setup}
\textbf{Benchmarks.} We evaluate retrieval-based research on BrowseComp-Plus (BC+) \citep{browsecomp}, novel understanding on NovelQA \citep{novelqa}, long-document reading on the English multiple-choice task of InfiniteBench \citep{infinitebench}, cross-session memory on LongMemEval-S \citep{longmemeval}, and interactive task completion on ALFWorld \citep{alfworld}. For NovelQA, we use book-separated PublicDomain training and CopyrightProtected evaluation partitions; ALFWorld uses the official unseen validation tasks. InfiniteBench and LongMemEval-S are used only for evaluation.

\textbf{Baselines and training stages.} We compare ReAct \citep{react}, FIFO truncation, LLMLingua-2 \citep{llmlingua2}, and the harness mechanisms of ACM \citep{acm}, AgentOCR \citep{agentocr}, and MemOCR \citep{memocr}. ACM-Post-Trained uses the authors' publicly released 9B checkpoint. ActiViM (harness), ActiViM (SFT), and ActiViM use the base, SFT, and SFT+GRPO checkpoints with our interface.

\textbf{Training protocol.} We train Qwen3.5-4B and Qwen3.5-9B \citep{qwen35} with two epochs of full-parameter dual-role SFT followed by one epoch of online GRPO. Both stages use BC+, NovelQA, and ALFWorld. We construct SFT demonstrations with Qwen3.5-397B-A17B, targeting 2,000 complete trajectories; GRPO uses 1,080 tasks. We use AdamW \citep{adamw}, with a learning rate of $10^{-5}$ and batch size 128 for SFT, and $10^{-6}$ and 8 tasks per batch for GRPO. The context limit is 128K. Each memory-interface variant completes this pipeline with its own demonstrations. Objective ablations share the SFT data, checkpoint, and visual interface, varying only the GRPO objective. Appendix~\ref{app:configuration} provides further training details.

\textbf{Metrics.} We report answer accuracy for the question-answering benchmarks and task success rate for ALFWorld. Cumulative tokens sum agent and compressor inputs and outputs (Equation~\ref{eq:cost}), averaged per task in thousands. Prefix-reuse FLOPs account for cached prefixes, sequence-length-dependent attention, and visual encoding across both roles. We report mean PFLOPs per task ($10^{15}$ FLOPs; Appendix~\ref{app:flops}). This metric shows whether lower token usage translates into computational savings when prefix caching is available during inference.

\begin{table*}[t]
\caption{\textbf{Ablation of memory interfaces on Qwen3.5-4B.} We report accuracy or task success (\%) and mean cumulative tokens per task (K). The variants change recall access, archive timing, or recall representation, with variant-specific data construction, SFT, and GRPO.}
\label{tab:memory}
\centering
\begingroup
\small
\renewcommand{\arraystretch}{1.05}
\setlength{\tabcolsep}{3pt}
\setlength{\resulttokenwidth}{\dimexpr(\linewidth-286pt)/5\relax}
\begin{tabular}{L{80pt}*{5}{S[table-format=2.2,table-column-width=28pt]S[table-format=4.2,table-column-width=\resulttokenwidth]}}
\toprule
\multirow{2}{*}{\textbf{Method}} & \multicolumn{2}{c}{\textbf{BC+}} & \multicolumn{2}{c}{\textbf{NovelQA}} & \multicolumn{2}{c}{\textbf{$\boldsymbol{\infty}$Bench}} & \multicolumn{2}{c}{\textbf{LongMemEval-S}} & \multicolumn{2}{c}{\textbf{ALFWorld}} \\
\cmidrule(lr){2-3}\cmidrule(lr){4-5}\cmidrule(lr){6-7}\cmidrule(lr){8-9}\cmidrule(lr){10-11}
 & \multicolumn{1}{c}{Acc.$\uparrow$} & \multicolumn{1}{c}{Tokens$\downarrow$} & \multicolumn{1}{c}{Acc.$\uparrow$} & \multicolumn{1}{c}{Tokens$\downarrow$} & \multicolumn{1}{c}{Acc.$\uparrow$} & \multicolumn{1}{c}{Tokens$\downarrow$} & \multicolumn{1}{c}{Acc.$\uparrow$} & \multicolumn{1}{c}{Tokens$\downarrow$} & \multicolumn{1}{c}{Acc.$\uparrow$} & \multicolumn{1}{c}{Tokens$\downarrow$} \\
\midrule
\rowcolor{oursbg} \textbf{ActiViM} & 39.33 & 1383.3 & 89.56 & 201.6 & 83.84 & 284.9 & 84.40 & 174.0 & 64.93 & 195.7 \\
No recall & 35.33 & 1123.7 & 86.13 & 181.8 & 80.79 & 265.0 & 81.80 & 168.0 & 64.18 & 201.8 \\
Passive compression & 30.67 & 1934.0 & 85.34 & 294.7 & 79.91 & 352.8 & 81.20 & 201.4 & 61.19 & 263.7 \\
Text recall & 38.00 & 2284.2 & 89.43 & 433.1 & 82.53 & 501.7 & 85.00 & 324.0 & 63.43 & 377.3 \\
\bottomrule
\end{tabular}
\endgroup
\space
\end{table*}

\begin{figure*}[t]
\centering
\includegraphics[width=\textwidth]{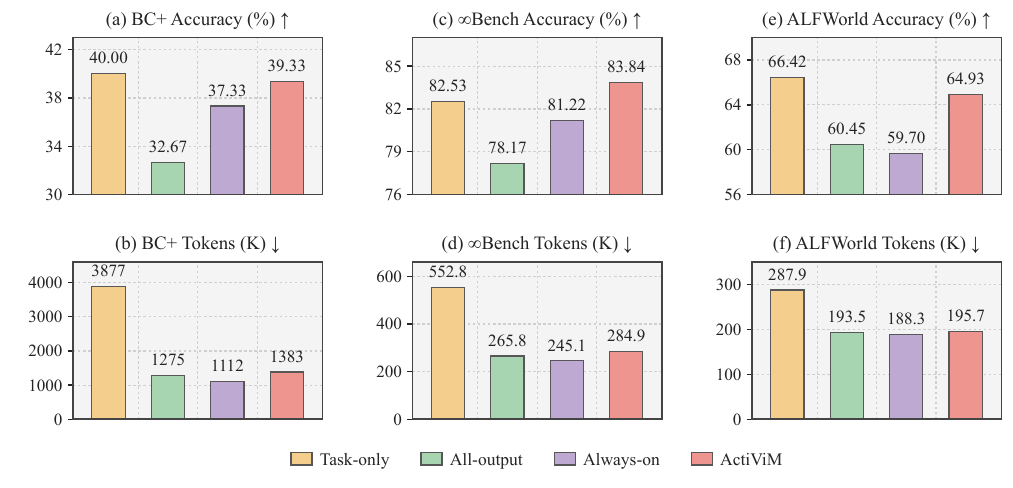}
\caption{\textbf{Effects of efficiency feedback on Qwen3.5-4B.} All variants share the SFT checkpoint and visual-memory interface. Task-only removes efficiency feedback, All-output assigns it to every generated field, and Always-on applies it whenever at least two episodes succeed. ActiViM uses field-specific, success-dependent feedback. Bars report accuracy and mean cumulative tokens per task.}
\label{fig:objectives}
\end{figure*}

\subsection{Task Completion and Memory Learning}
\textbf{Task completion and token cost.} ActiViM achieves the highest accuracy on all five benchmarks at both scales (Table~\ref{tab:main}). Relative to ReAct, it improves accuracy in all ten scale--task pairs and reduces cumulative tokens in nine. On BC+, the 9B model reaches 48.00\%, compared with 28.00\% for ReAct and 42.00\% for ACM-Post-Trained, while reducing token use by 56.6\%, from ACM-Post-Trained's 2,786.7K to 1,209.2K per task.

\textbf{Balancing accuracy and token efficiency.} AgentOCR struggles with large visual-history inputs, producing incoherent responses that impair task completion. ActiViM pairs compact textual memory with on-demand visual recall, preserving useful details while controlling token use. Accuracy gains extend to InfiniteBench and LongMemEval-S, both excluded from training. Only 9B LongMemEval-S uses slightly more tokens than ReAct.

\textbf{Learning to use compact memory.}
\label{sec:stages}
Dual-role SFT improves harness accuracy by 1.75--8.67 points across all ten scale--task pairs, with fewer tokens in nine. On 4B BC+, accuracy rises from 22.67\% to 28.67\% as tokens fall from 3,249.7K to 1,927.3K.

GRPO further improves accuracy by 1.32--10.66 points and reduces tokens by 4.7--38.8\% relative to SFT across all ten pairs. On 4B NovelQA, accuracy rises from 85.87\% to 89.56\% as tokens fall from 329.2K to 201.6K. With the interface unchanged, trajectory feedback improves task execution beyond the policy learned from demonstrations.

\begin{figure*}[t]
\centering
\includegraphics[width=\textwidth]{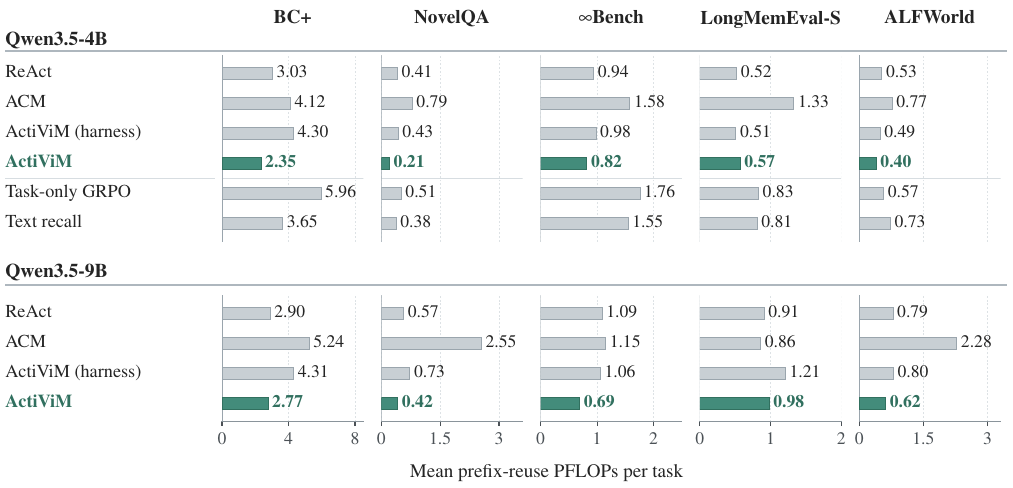}
\caption{\textbf{Prefix-reuse computation on Qwen3.5-4B and Qwen3.5-9B.} Bars show mean PFLOPs per task ($10^{15}$ FLOPs; lower is better). Each benchmark shares an axis range across scales. ActiViM uses fewer FLOPs than the harness in nine of ten scale--task pairs.}
\label{fig:compute}
\end{figure*}

\subsection{Active Compression and Visual Recall}
\label{sec:memory_ablations}
We compare three memory-interface variants on Qwen3.5-4B to examine archive timing, access to archived details, and the representation used for recall (Table~\ref{tab:memory}).

\textbf{Proactive compression improves accuracy and cost.} Passive compression retains recall but forces an archive operation whenever the context limit is reached. Letting the agent select the timing and range improves accuracy by 3.20--8.66 points and reduces tokens by 13.6--31.6\% across all five tasks. On BC+, accuracy rises from 30.67\% to 39.33\% as tokens fall from 1,934.0K to 1,383.3K. These gains support proactive archiving guided by task progress.

\textbf{Recall preserves access to omitted detail.} Removing recall lowers accuracy by 0.75--4.00 points across all five benchmarks, with lower token use on four. The agent cannot revisit archived details when they become relevant, leaving later decisions dependent on what the summary preserved. The recall controls distinguish access to omitted detail from the cost of restoring it. Appendix~\ref{app:cases} illustrates how this access supports later decisions.

\textbf{Visual recall lowers trajectory cost.}
\label{sec:carrier}
Text recall retains the directory and archive IDs but stores and retrieves history as text, with corresponding demonstrations and text-based SFT and GRPO. Visual recall reduces cumulative tokens by 39.4--53.5\%, with accuracy changes ranging from \mbox{$-0.60$ to $+1.50$} points. Text recall restores lengthy passages to the context, increasing the token cost of subsequent calls that carry the recalled content.

\subsection{Efficiency Feedback and Task Completion}
\label{sec:objectives}
Figure~\ref{fig:objectives} compares four GRPO objectives on BC+, InfiniteBench, and ALFWorld. Each branch starts from the same 4B SFT checkpoint and visual interface, collects its own online trajectories, and uses the shared cost reference $C_0$ when applying efficiency feedback.

\textbf{Efficiency feedback improves token allocation.} Task-only GRPO improves accuracy over SFT but increases tokens by 17.9--101.2\%. ActiViM improves both metrics over SFT, using 32.0--64.3\% fewer tokens than task-only, with accuracy changes ranging from \mbox{$-1.49$ to $+1.31$} points. Outcome-only feedback rewards success without distinguishing the costs of successful solutions. Comparing complete-trajectory costs adds this distinction, encouraging economical memory use while task feedback continues to reward successful task completion.

\textbf{Field selection preserves task performance.} Relative to ActiViM, all-output feedback saves 1.1--7.9\% of tokens but lowers accuracy by \mbox{4.48--6.66} points across all three tasks. These results support concentrating efficiency feedback on fields that control future inputs, while reasoning and answers receive task feedback alone.

\textbf{Success-dependent injection regulates cost pressure.} The adaptive gate improves accuracy by \mbox{2.00--5.23} points over always-on feedback, with 3.9--24.4\% more tokens. Always-on feedback applies cost pressure at every eligible update, while the adaptive gate relaxes this pressure in less successful groups. By giving task completion greater priority, the gate helps avoid excessive pressure to compress at the expense of downstream task accuracy.

\subsection{Token Usage and Prefix-Reuse Computation}
\label{sec:toolcost}
Figure~\ref{fig:compute} reports computation with prefix caching. ActiViM uses fewer FLOPs than the harness in nine of ten scale--task pairs. The harness uses more FLOPs than ReAct in seven pairs, whereas the trained policy uses less in eight. These results link computational savings to learned memory use.

On BC+, InfiniteBench, and ALFWorld, the full objective reduces FLOPs by 29.8--60.6\% relative to task-only GRPO. Across all five tasks, visual recall uses 29.6--47.1\% fewer FLOPs than text recall. These comparisons examine efficiency learning under a fixed interface and policies trained with different recall representations. Efficiency feedback and visual recall both reduce computation under prefix caching, with visual encoding included in the FLOP count.

These metrics provide complementary views of memory efficiency. Cumulative tokens capture total input and output usage, while prefix-reuse FLOPs account for caching, sequence lengths, and visual encoding.

\section{Conclusion}
ActiViM turns visual compression into active memory management guided by task progress. Joint training connects the agent's archive and recall decisions with the compressor's summaries through complete-trajectory feedback. Across all five benchmarks, GRPO improves accuracy and reduces cumulative tokens beyond SFT on Qwen3.5-4B and Qwen3.5-9B. The 4B controls show complementary roles for recoverable visual evidence and efficiency feedback: recall preserves access to detail, while cost-aware learning reduces the cost of task execution. Together, these findings support evaluating a memory operation through both the evidence it makes available and the cost of carrying or recovering that evidence in subsequent inputs.
\par

\clearpage
\section*{Impact Statement}
This work develops memory management for agents that retrieve information and interact with environments. Its intended benefit is to reduce cumulative model usage while supporting task completion. Visual archives keep detailed information accessible for later decisions, while learned memory control reduces the amount of history repeatedly processed during execution. Together, these capabilities support more efficient information gathering and sustained task execution within practical computational budgets.

\section*{AI Use Statement}
Generative AI tools were used to refine author-written text and assist with code implementation. As detailed in Appendix~\ref{app:configuration}, generative AI models were also used to generate training demonstrations and perform automated answer evaluation. The authors carefully reviewed all AI-assisted work and take full responsibility for the work.

\bibliography{references}
\bibliographystyle{icml2027}
\clearpage
\appendix
\onecolumn
\section{Training Objective and Policy Updates}
\label{app:training}
\subsection{Policy Objective}
We optimize the combined task and efficiency advantages in Equation~\ref{eq:advantage} using the clipped GRPO surrogate \citep{ppo,grpo}. Let $x_{i,d}$ and $y_{i,d}$ denote the original multimodal input and generated output of call $d$ in episode $i$. The token-level importance ratio is $\rho_{i,d,k}(\theta)=\pi_\theta(y_{i,d,k}\mid x_{i,d},y_{i,d,<k})/\pi_{\mathrm{old}}(y_{i,d,k}\mid x_{i,d},y_{i,d,<k})$. Both policies are conditioned on the same input and output prefix, preserving the information available when each decision was made.

Let $q_{i,d,k}$ mark valid generated tokens, excluding input and padding. For episode $i$, $N_i=\sum_{d,k}q_{i,d,k}$ counts generated tokens across both roles. The loss for a group of $G$ complete episodes is
\begin{equation}
\mathcal L_{\mathcal G}(\theta)=-\frac{1}{G}\sum_{i=1}^{G}\frac{1}{N_i}
\sum_{d,k}q_{i,d,k}\min\left\{
\rho_{i,d,k}(\theta)\widetilde A_{i,d,k},
\operatorname{clip}(\rho_{i,d,k}(\theta),1-\delta,1+\delta)\widetilde A_{i,d,k}
\right\},
\end{equation}
where $\delta$ is the clipping width. The loss first averages over valid output tokens within each episode, then over episodes and task groups. Agent and compressor outputs contribute to the same episode-level objective. Both advantages enter a single clipped surrogate without subsequent whitening, and the normalization includes unmasked and zero-advantage outputs.

\begin{table}[h]
\caption{\textbf{Feedback assignment for agent and compressor outputs.} Task feedback applies to every field; the efficiency mask selects routing and memory fields, shown in gray.}
\label{tab:masks}
\centering\small
\renewcommand{\arraystretch}{1.30}
\setlength{\tabcolsep}{4pt}
\begin{tabularx}{\textwidth}{L{.47\textwidth}C{.09\textwidth}Y}
\toprule
\textbf{Generated field} & \textbf{Efficiency\newline mask} & \textbf{Role in the trajectory}\\
\midrule
\rowcolor{oursbg}
Tool name or action-routing field & 1 & Select task action, archive creation, or recall.\\
\rowcolor{oursbg}
Start and end steps of the archive interval & 1 & Choose the contiguous interval to archive.\\
\rowcolor{oursbg}
Identifier of the recalled archive & 1 & Choose which visual archive returns to the input.\\
\rowcolor{oursbg}
Local summary and directory topic & 1 & Determine persistent text and directory content.\\
\midrule
Task arguments (query, document ID, environment command) & 0 & Learn task execution from the task advantage.\\
Reasoning, explanations, and final answer text & 0 & Learn task completion from task feedback alone.\\
Generic JSON syntax, fixed keys, shared wrappers & 0 & Keep syntax outside semantic efficiency fields.\\
\bottomrule
\end{tabularx}
\end{table}

\textbf{Field assignment.} We set the efficiency mask to one for action routing, archive boundaries, recall targets, and the compressor's summary and directory topic (Table~\ref{tab:masks}). These fields receive both task and efficiency feedback because they determine subsequent operations and the contents of future inputs. The mask is zero for task arguments, reasoning, explanations, final answers, and structural syntax, which receive task feedback alone. Efficiency feedback thus targets how memory is managed, while task feedback trains the policy to use that memory for successful task completion.

\subsection{Training with Context Snapshots}
Archiving replaces selected history with a summary and updates the directory, while recall replaces the active image. We train on snapshots of the context available at generation time, rather than reconstructing earlier decisions from the final rewritten context \citep{contextpilot}. Each context rewrite starts a new segment: the action that triggers it is evaluated under the preceding snapshot, and later outputs under the updated one. Adjacent calls can share a segment when the earlier input and output form an exact prefix of the later input and their role and nontext inputs remain unchanged.

For each snapshot, we compute policy probabilities and loss for newly generated outputs under their original input and output prefix. Previously generated text carried into a later snapshot provides conditioning without contributing the same generation loss again. Compressor summaries and directory topics are trained under the compressor's own snapshot and subsequently enter the agent's context as inputs. Snapshots from the same episode share its task and efficiency advantages, with the field masks and sampled group gate applied as defined above. Their loss contributions are summed and normalized by the episode's total number of valid generated tokens $N_i$.

\section{Experimental Details}
\label{app:configuration}
\subsection{Training Data and Configuration}
We train Qwen3.5-4B and Qwen3.5-9B with the same SFT and GRPO configuration. Qwen3.5-397B-A17B generates the teacher trajectories, and qualified successful episodes provide call-level supervision for agent actions and compressor outputs. Table~\ref{tab:data_allocation} summarizes the SFT construction targets, GRPO task allocation, and evaluation sets.
\begin{table}[ht]
\caption{\textbf{Training data allocation and evaluation sets for both model scales.} SFT counts specify construction targets for qualified complete trajectories, each yielding multiple call-level examples. GRPO counts specify task quotas for online training.}
\label{tab:data_allocation}
\centering\small
\renewcommand{\arraystretch}{1.08}
\setlength{\tabcolsep}{4pt}
\begin{tabularx}{\textwidth}{L{.24\textwidth}*{3}{S[table-format=4.0,table-column-width=.125\textwidth]}Y}
\toprule
\textbf{Dataset} & \multicolumn{1}{C{.125\textwidth}}{\textbf{Available\newline training tasks}} & \multicolumn{1}{C{.125\textwidth}}{\textbf{SFT trajectory\newline target}} & \multicolumn{1}{C{.125\textwidth}}{\textbf{GRPO\newline task quota}} & \textbf{Evaluation}\\
\midrule
BrowseComp-Plus & 680 & 400 & 680 & 150 held-out tasks\\
NovelQA & 1548 & 1000 & 200 & 757 CopyrightProtected questions\\
ALFWorld & 3553 & 600 & 200 & 134 unseen validation tasks\\
\midrule
\mbox{$\infty$Bench} (English MC) & {---} & {---} & {---} & 229 questions\\
LongMemEval-S & {---} & {---} & {---} & 500 questions\\
\midrule
\rowcolor{oursbg}
\textbf{Total training allocation} & \bfseries 5781 & \bfseries 2000 & \bfseries 1080 & \\
\bottomrule
\end{tabularx}
\end{table}

For the memory-interface ablations in Section~\ref{sec:memory_ablations}, each variant uses its own demonstrations and completes dual-role SFT followed by online GRPO. In the GRPO objective ablations in Section~\ref{sec:objectives}, all four variants share the SFT data, checkpoint, interface, task pool, budgets, and update settings, while collecting their own online trajectories. Their efficiency scores use the same cost reference calibrated from the common SFT policy on training tasks. BC+ demonstrations are drawn from the task pool used for GRPO. Table~\ref{tab:training_configuration} gives the optimization settings and model-call budgets. The agent and compressor share policy parameters throughout both training stages.

\begin{table}[ht]
\caption{\textbf{Training and visual-memory configuration.} These settings apply to Qwen3.5-4B and Qwen3.5-9B.}
\label{tab:training_configuration}
\centering\small
\renewcommand{\arraystretch}{1.08}
\setlength{\tabcolsep}{4pt}
\begin{tabularx}{\textwidth}{L{.35\textwidth}Y}
\toprule
\textbf{Setting} & \textbf{Value}\\
\midrule
\rowcolor{groupbg}
\multicolumn{2}{l}{\textbf{Policy and training schedule}}\\
SFT demonstration teacher & Qwen3.5-397B-A17B\\
Parameter updates & Full parameter, both roles, SFT then online GRPO\\
Stage allocation & 2 SFT epochs; 1 online GRPO epoch\\
Batch size & SFT: 128; GRPO: 8 tasks\\
Rollouts per task & 8\\
GRPO update passes & 1 per rollout batch\\
\midrule
\rowcolor{groupbg}
\multicolumn{2}{l}{\textbf{Optimization and model calls}}\\
Optimizer & AdamW\\
Learning rate & SFT: $10^{-5}$; GRPO: $10^{-6}$\\
GRPO clip width $\delta$; $\lambda$; $\epsilon$ & $0.2$; $0.05$; $10^{-6}$\\
Context limit & 128K tokens\\
Maximum generated output per call & 16,384 tokens\\
Rollout sampling & vLLM; temperature 1\\
\midrule
\rowcolor{groupbg}
\multicolumn{2}{l}{\textbf{Visual archive}}\\
Archive rendering & One PNG; fixed 10-pixel font; 2-pixel line spacing\\
Archive layout & 1--8 columns; 1,024 pixels per column\\
Archive image target & At most 16,384 estimated visual tokens\\
\bottomrule
\end{tabularx}
\end{table}

\subsection{Evaluation Benchmarks}
\textbf{BrowseComp-Plus.} BrowseComp-Plus (BC+) \citep{browsecomp} evaluates research agents that answer factual questions by searching a fixed document corpus. Its questions require iterative evidence gathering and reasoning over clues from retrieved documents. We adopt ACM's split of 680 training tasks and 150 held-out tasks \citep{acm}. We report answer accuracy, with GPT-5.6 Terra applying the benchmark's official judging template.

\textbf{NovelQA.} NovelQA \citep{novelqa} pairs complete English novels with questions about narrative details, characters, and events. It assesses retrieval of fine-grained information and reasoning across passages that may be widely separated in a book. We use its multiple-choice setting with book-separated PublicDomain training and CopyrightProtected evaluation partitions. Evaluation covers 757 CopyrightProtected questions, and accuracy is computed from the parsed answer option.

\textbf{InfiniteBench.} InfiniteBench \citep{infinitebench} evaluates understanding of long contexts through multiple tasks. We use its English multiple-choice reading task, in which each instance provides a long book context, a question, and candidate answers. This task tests whether the model can identify and use relevant information within an extended narrative. We reserve this benchmark for evaluation and report answer accuracy over all 229 questions.

\textbf{LongMemEval-S.} LongMemEval \citep{longmemeval} evaluates whether assistants can answer questions using information from earlier conversation sessions. Its timestamped dialogue histories test information extraction, reasoning across sessions, temporal reasoning, knowledge updates, and abstention when evidence is absent. We use the LongMemEval-S configuration, containing 500 questions, exclusively for evaluation. GPT-5.6 Terra judges the generated responses against reference answers to compute answer accuracy.

\textbf{ALFWorld.} ALFWorld \citep{alfworld} provides interactive household environments in which agents pursue goals through textual observations and actions. Completing a task requires planning an action sequence, tracking objects and their states, and adapting to feedback from the environment. We train on its training partition and evaluate on the 134 official unseen validation tasks. Task success is determined by the environment's \texttt{won} signal.

\section{Prefix-Reuse FLOPs Computation}
\label{app:flops}
We estimate computation from the leading matrix operations, counting one multiply--accumulate as two FLOPs following \citet[Appendix~C]{clm}. The estimate combines language-model prefill and decoding with visual encoding, using the architecture parameters in Table~\ref{tab:flops_parameters}.

\subsection{Language-Model Prefill and Decoding}
For call $d$ in trajectory $i$, let $P=P_{i,d}$ be the input length after multimodal processing, $R=R_{i,d}$ the reusable prefix length, $U=P-R$ the uncached input length, and $O=O_{i,d}$ the generated length. Input lengths include text and visual tokens. The reusable prefix is determined by matching the input against the cache available for that call. When archiving or recall changes the context, prefill resumes at the first changed position.

\textbf{Per-call computation.} Using the leading matrix-operation terms in CLM, we compute
\begin{equation}
\begin{aligned}
F_{\mathrm{prefill}}(U;R)
 &= C_{\mathrm{token}}U
  + C_{\mathrm{attn}}\left(RU+\frac{U^2}{2}\right),\\
F_{\mathrm{decode}}(O;P)
 &= C_{\mathrm{token}}O
  + C_{\mathrm{attn}}\left(PO+\frac{O^2}{2}\right).
\end{aligned}
\label{eq:prefix_call_flops}
\end{equation}
The $RU$ term accounts for uncached input attending to the retained prefix; $U^2/2$ accounts for attention within that input. During decoding, generated tokens attend to the $P$ input positions and to preceding generated tokens. The coefficients capture token-wise computation and full-attention interactions, respectively.

\textbf{Architecture-dependent coefficients.} Qwen3.5 combines full-attention layers and Gated DeltaNet layers. Let $D_{\mathrm{LM}}$ be the language-model width, $I_{\mathrm{LM}}$ the feed-forward intermediate width, and $L=L_{\mathrm{attn}}+L_{\mathrm{lin}}$ the total number of layers. In full-attention layers, $h_q$ and $h_{kv}$ are the query and key/value head counts and $d_h$ is the head dimension. In Gated DeltaNet layers, $h_k,h_v$ and $d_k,d_v$ denote the key/value head counts and dimensions. Following CLM's Equations~(7)--(8),
\begin{equation}
\begin{aligned}
C_{\mathrm{token}}
 &= 6L D_{\mathrm{LM}}I_{\mathrm{LM}}\\
 &\quad+L_{\mathrm{attn}}\left[
  2D_{\mathrm{LM}}(2h_qd_h+2h_{kv}d_h)
  +2h_qd_hD_{\mathrm{LM}}\right]\\
 &\quad+L_{\mathrm{lin}}\left[
  2D_{\mathrm{LM}}(2h_kd_k+2h_vd_v+2h_v)
  +2h_vd_vD_{\mathrm{LM}}\right],\\
C_{\mathrm{attn}}
 &= 4L_{\mathrm{attn}}h_qd_h.
\end{aligned}
\label{eq:flops_coefficients}
\end{equation}
The three terms in $C_{\mathrm{token}}$ count the gated feed-forward networks, full-attention projections with their output gate, and Gated DeltaNet projections. Table~\ref{tab:flops_parameters} gives the official model configurations and resulting coefficients. Each main-agent and compressor call uses the coefficients of the model executing that call.

\begin{table}[ht]
\caption{\textbf{Architecture parameters for prefix-reuse FLOPs.} Values follow the official \href{https://huggingface.co/Qwen/Qwen3.5-4B/blob/main/config.json}{Qwen3.5-4B} and \href{https://huggingface.co/Qwen/Qwen3.5-9B/blob/main/config.json}{Qwen3.5-9B} configurations. The language-model coefficients use Equation~\ref{eq:flops_coefficients}; visual parameters enter Equation~\ref{eq:vision_flops}.}
\label{tab:flops_parameters}
\centering\small
\renewcommand{\arraystretch}{1.08}
\setlength{\tabcolsep}{6pt}
\begin{tabularx}{\textwidth}{Y l r r}
\toprule
\textbf{Parameter} & \textbf{Symbol} & \multicolumn{1}{c}{\textbf{Qwen3.5-4B}} & \multicolumn{1}{c}{\textbf{Qwen3.5-9B}}\\
\midrule
\multicolumn{4}{c}{\textit{Language model}}\\
Total / full-attention / linear-attention layers & $L/L_{\mathrm{attn}}/L_{\mathrm{lin}}$ & $32/8/24$ & $32/8/24$\\
Hidden width & $D_{\mathrm{LM}}$ & \num{2560} & \num{4096}\\
Feed-forward intermediate width & $I_{\mathrm{LM}}$ & \num{9216} & \num{12288}\\
Full-attention head counts and dimension & $(h_q,h_{kv},d_h)$ & $(16,4,256)$ & $(16,4,256)$\\
Gated DeltaNet head counts and dimensions & $(h_k,h_v,d_k,d_v)$ & $(16,32,128,128)$ & $(16,32,128,128)$\\
Token-wise FLOPs coefficient & $C_{\mathrm{token}}$ & \num{7138181120} & \num{13837008896}\\
Attention FLOPs coefficient & $C_{\mathrm{attn}}$ & \num{131072} & \num{131072}\\
\midrule
\multicolumn{4}{c}{\textit{Visual encoder}}\\
Depth & $L_v$ & $24$ & $27$\\
Hidden width & $D_v$ & \num{1024} & \num{1152}\\
MLP intermediate width & $I_v$ & \num{4096} & \num{4304}\\
\bottomrule
\end{tabularx}
\end{table}

\subsection{Visual-Encoder Computation}
Let $\mathcal E_{i,d}$ contain the images actually encoded by the visual tower in a call, and let $n_j$ be image $j$'s patch count before spatial merging. The visual computation is
\begin{equation}
F_{\mathrm{vision},i,d}=\sum_{j\in\mathcal E_{i,d}}V(n_j).
\label{eq:vision_call_flops}
\end{equation}
Following the Qwen visual-tower \href{https://github.com/vllm-project/vllm/blob/v0.19.1/vllm/model_executor/models/qwen3_vl.py\#L141-L375}{implementation}, the principal matrix-operation cost for one image is
\begin{equation}
\begin{aligned}
V(n)
 &= \underbrace{2n\,c\,\tau p^2D_v}_{\text{patch embedding}}\\
 &\quad+L_v\left(
 \underbrace{8nD_v^2}_{\text{QKV and output projections}}
 +\underbrace{4n^2D_v}_{\text{bidirectional attention}}
 +\underbrace{4nD_vI_v}_{\text{MLP}}
 \right)\\
 &\quad+\underbrace{\frac{2n}{s^2}
 \left[(s^2D_v)^2+(s^2D_v)D_{\mathrm{LM}}\right]}_{\text{patch merger and projection}}.
\end{aligned}
\label{eq:vision_flops}
\end{equation}
Here, $c=3$ is the number of image channels, $\tau=2$ the temporal patch size, $p=16$ the spatial patch size, and $s=2$ the spatial merge factor. The visual tower has $L_v$ layers, hidden width $D_v$, and MLP intermediate width $I_v$ (Table~\ref{tab:flops_parameters}). Its patch merger groups $s^2$ patches into features of width $s^2D_v$ and projects them to $n/s^2$ tokens of width $D_{\mathrm{LM}}$.

Substituting the two configurations yields
\begin{equation}
\begin{aligned}
V_{\mathrm{4B}}(n) &= 620{,}756{,}992\,n+98{,}304\,n^2,\\
V_{\mathrm{9B}}(n) &= 845{,}733{,}888\,n+124{,}416\,n^2.
\end{aligned}
\label{eq:vision_instantiated}
\end{equation}
\textbf{Trajectory-level aggregation.} We sum the prefill, decoding, and visual-encoding costs over the main-agent and compressor calls in each task. Using the call set $\mathcal T_i$ from Equation~\ref{eq:cost}, Figure~\ref{fig:compute} reports the mean computation over $N$ evaluated tasks:
\begin{equation}
\overline F_{\mathrm{PFLOPs}}
=\frac{1}{10^{15}N}\sum_{i=1}^{N}\sum_{d\in\mathcal T_i}
\left[F_{\mathrm{prefill}}(U_{i,d};R_{i,d})
+F_{\mathrm{decode}}(O_{i,d};P_{i,d})
+F_{\mathrm{vision},i,d}\right].
\label{eq:prefix_benchmark_flops}
\end{equation}

\section{Case Studies of Memory Decisions}
\label{app:cases}
\begin{figure}[ht]
\centering
\includegraphics[width=\textwidth]{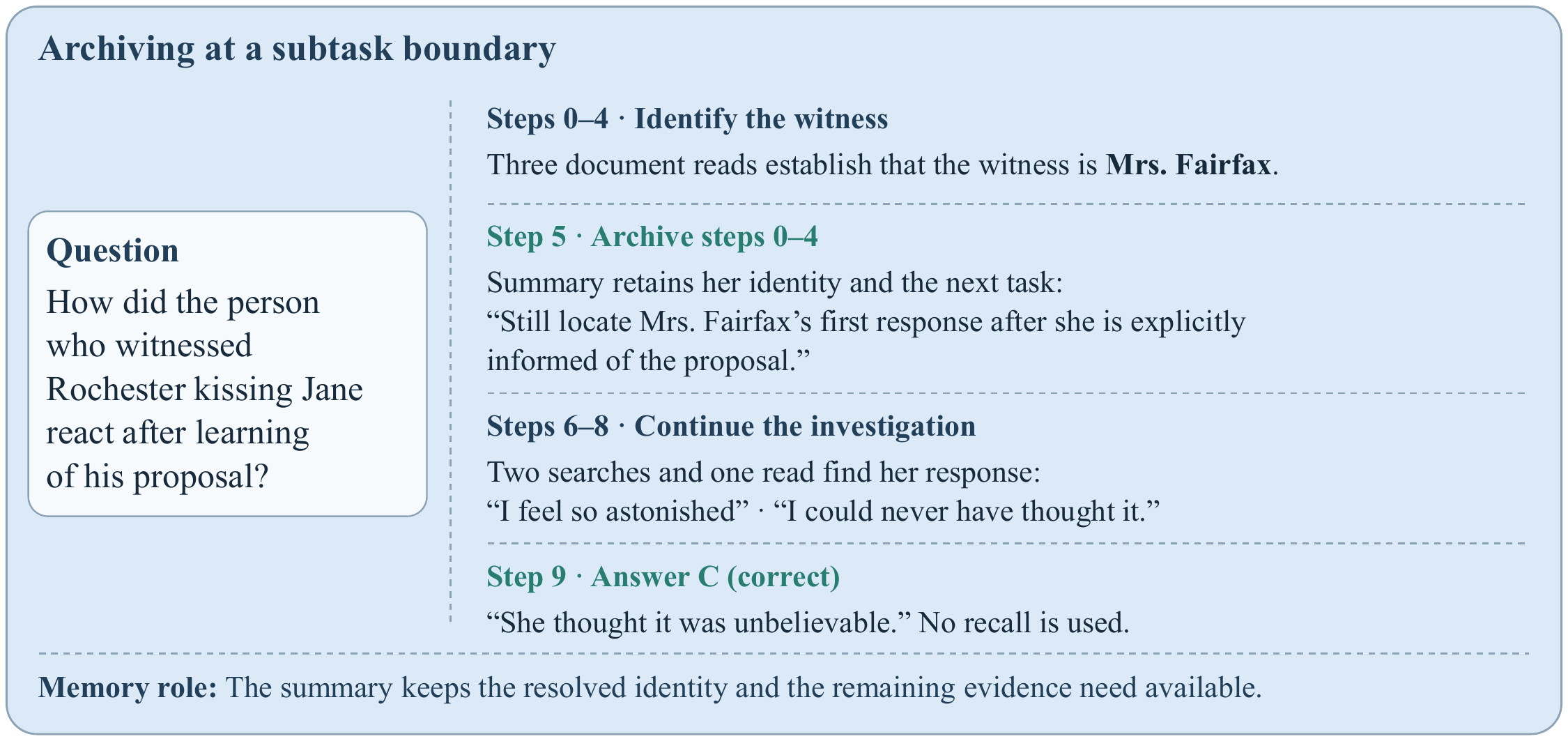}
\caption{\textbf{Archiving between two evidence needs.} A \textit{Jane Eyre} trajectory, organized by question and selected steps. Green marks memory actions and the correct answer.}
\label{fig:case_archive}
\label{app:case_boundary}
\end{figure}

\begin{figure}[ht]
\centering
\includegraphics[width=\textwidth]{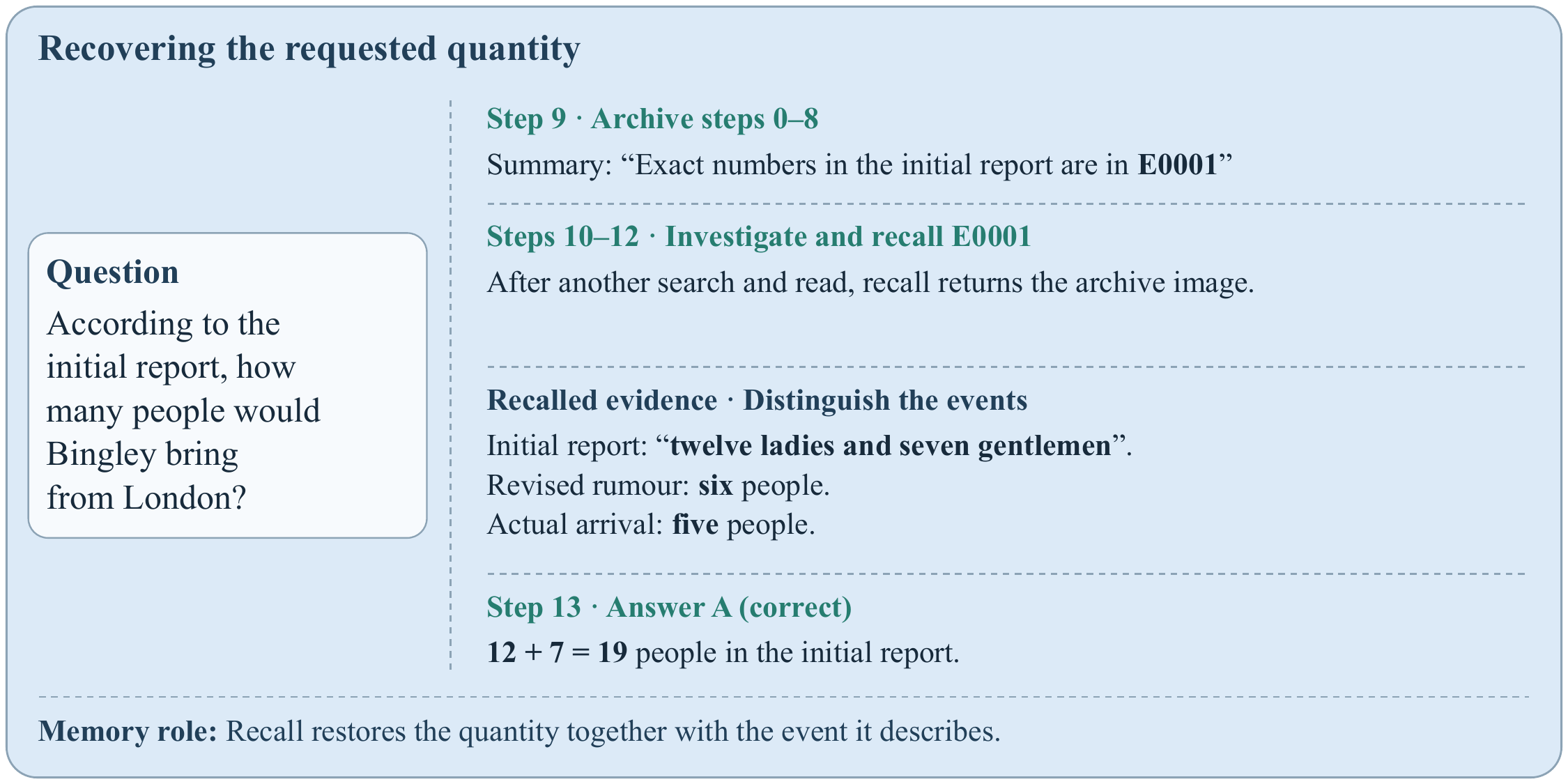}
\caption{\textbf{Recovering a quantity omitted from the summary.} Selected steps from the \textit{Pride and Prejudice} example in Figure~\ref{fig:mechanism}. The right column separates retained memory from recalled evidence and identifies the event associated with each count.}
\label{fig:case_quantity}
\label{app:case_quantities}
\end{figure}

\begin{figure}[ht]
\centering
\includegraphics[width=\textwidth]{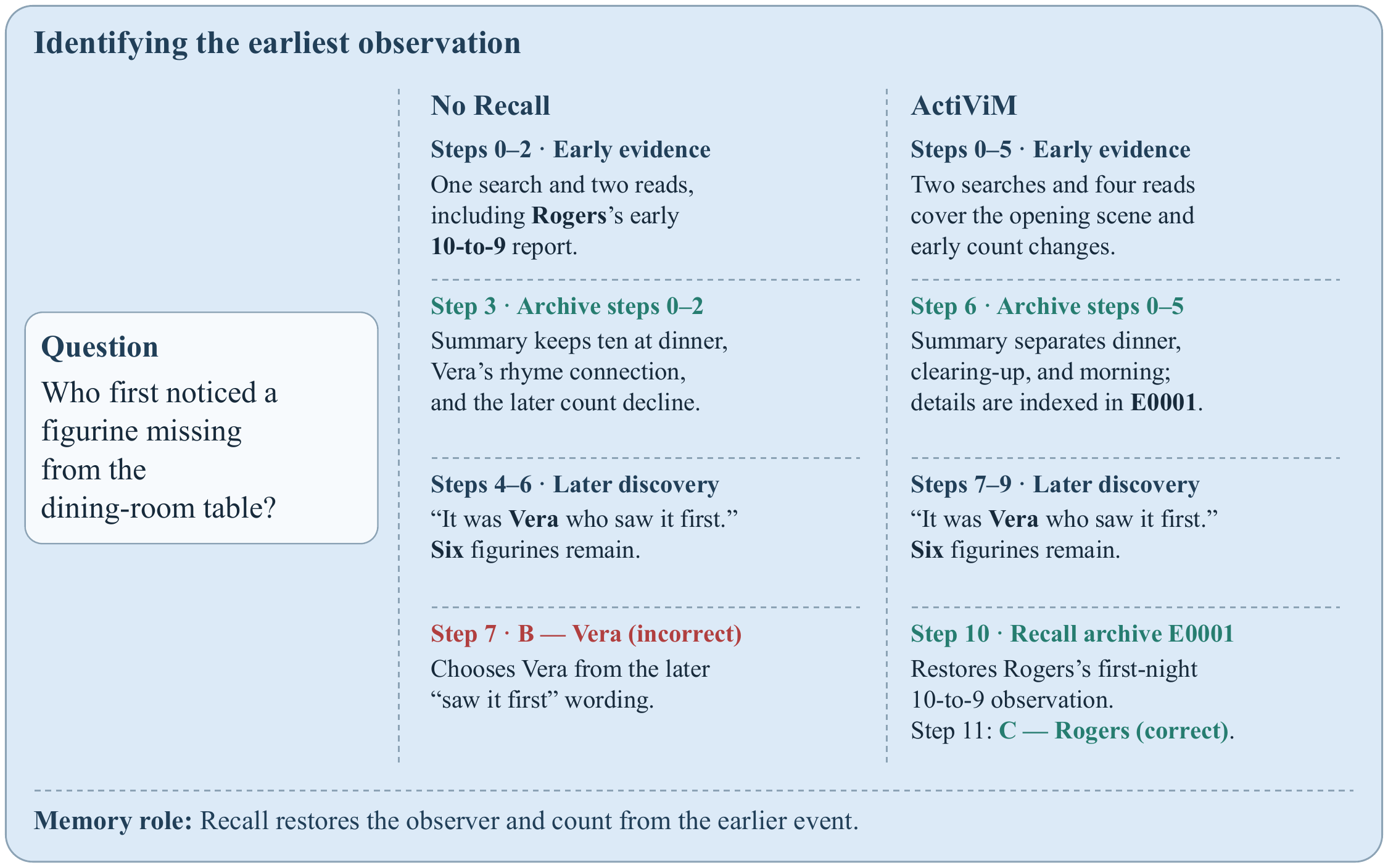}
\caption{\textbf{Recalling evidence to resolve event order.} No Recall and ActiViM trajectories for a question from \textit{And Then There Were None}. Each column follows its own step numbers, compression range, and retained summary through the later six-figurine scene to the answer. Red marks the incorrect answer; green marks memory actions and the correct outcome.}
\label{fig:case_contrast}
\label{app:case_chronology}
\end{figure}

Figures~\ref{fig:case_archive}--\ref{fig:case_contrast} examine three NovelQA cases: proactive archiving, recovery of an omitted quantity, and recall of an earlier observation. Selected steps and abbreviated excerpts show how memory operations support later decisions.

\end{document}